\documentclass{article}
\usepackage{acra}
\usepackage{graphicx}
\usepackage{amsmath}
\usepackage{booktabs}
\usepackage{tikz}
\usetikzlibrary{shapes.geometric,arrows.meta,positioning,fit}
\usepackage{algorithm}
\usepackage{algpseudocode}
\usepackage{hyperref}
\usepackage{orcidlink}
\hypersetup{hidelinks}

\title{Fused LiDAR-Altimeter Hazard Segmentation for Europa Landing\\
Under Radiation-Degraded Sensing Conditions}
\author{
Lachlan Downs$^{1}$ and
Mehala Balamurali\,\orcidlink{0000-0003-0083-5772}$^{1,2}$\\[2mm]
$^{1}$School of Aerospace, Mechanical and Mechatronic Engineering,\\
$^{2}$Australian Centre for Field Robotics,\\
The University of Sydney, Australia\\[1mm]
\texttt{ldow6610@uni.sydney.edu.au; mehala.balamurali@sydney.edu.au}\\
}

\begin{document}

\maketitle

\begin{abstract}
A landed mission to Europa's chaos terrain must select a safe touchdown site autonomously, using sensors that degrade under one of the solar system's most intense radiation environments. This paper reports a fused LiDAR-altimeter hazard segmentation pipeline for this problem: terrain synthesised on real NASA/USGS Europa Digital Terrain Models via calibrated fractional Brownian motion, a flash-LiDAR and radar-altimeter sensor rig simulated in Gazebo/ROS2 and parameterised to NASA's ELSA instrument, two trained U-Net hazard segmentation models, a LiDAR-only baseline (Model A) and a LiDAR+altimeter fusion model (Model B), and a neuro-symbolic decision layer that reasons about sensor trust under radiation.

Evaluated on 675 held-out real-terrain samples, Model A and Model B achieve comparable clean-condition mean IoU of 0.318 and 0.316. Under simulated radiation degradation this parity breaks down: at the highest dose (300 krad(Si)), Model B retains a mIoU of 0.228 against Model A's 0.142, an advantage that grows from +0.022 at zero dose to a stable +0.086 from 150 krad(Si) onward. This is the first real, quantitative confirmation that altimeter fusion degrades more gracefully than LiDAR-only perception as radiation dose rises.

The authors also show that an absolute, physically-derived slope/roughness hazard threshold gives more informative, tile-specific labelling than a relative, rank-based scheme, and that the neuro-symbolic decision layer tightens its landing-site margins and abstains as inter-model disagreement grows with simulated dose. The pipeline is implemented and verified end-to-end; extending this comparison to the full ~345,000-sample dataset via institutional GPU compute access is ongoing work.

\end{abstract}

\section{Introduction}

Europa, one of Jupiter's Galilean moons, harbours a global subsurface
ocean beneath its icy shell and is a high-priority astrobiology target
for NASA's Europa Lander concept \cite{hand2017sdt}. Landing on Europa
poses challenges with no direct analogue in prior planetary missions,
arising from two compounding factors. First, the surface is dominated by
chaos terrain (fractured, displaced, and refrozen ice plates) that
exhibits the greatest small-scale roughness of any geological unit on
Europa \cite{steinbrugge2020}. The best available topographic data, the
NASA/USGS Controlled Digital Terrain Models derived from Galileo Solid
State Imager imagery, have pixel spacings of 60--750\,m
\cite{bland2021}, far coarser than the metre-scale hazard features that
determine lander stability at touchdown. Site pre-selection from orbital
data alone therefore cannot guarantee safe terrain, motivating onboard
autonomous hazard detection. Second, Europa orbits within one of the
most intense radiation belts in the solar system
\cite{bolton2004,paranicas2009,nordheim2022}; a lander would accumulate
on the order of 1.5--1.7\,Mrad of total ionising dose over a mission
lifetime, and flash-LiDAR detectors begin to degrade at doses as low as
approximately 10\,krad(Si) \cite{sun2018}. Any autonomous hazard
detection system must therefore be evaluated not just under clean
sensing conditions, but under the sensor degradation it will actually
experience during descent.

This paper addresses three gaps identified in the literature for this
project: no published hazard segmentation pipeline has been designed or
evaluated specifically for Europa's chaos terrain; no published work
applies a dose-dependent LiDAR noise model across a simulated Europa
descent sequence; and no study has quantified the protective effect of
radar-altimeter fusion as a software-level countermeasure to progressive
radiation-induced LiDAR degradation during a Europa descent. This paper reports progress across
an eight-objective methodology encompassing terrain synthesis, sensor
simulation, dataset generation, model training, and a radiation
degradation comparison, and, unlike an earlier phase of this project
in which the degradation comparison was still pending data, the
central comparison is now complete and reported directly. The specific
contributions are as follows:
\begin{itemize}
\item A Gazebo/ROS2 simulation of a flash-LiDAR and radar-altimeter
  descent sensor rig, parameterised to the ELSA instrument, with three
  engine-level defects identified and corrected during development
  (Section~\ref{sec:sim});
\item A comparison of relative (rank-based) and absolute
  (physically-derived) hazard labelling schemes, showing the latter
  produces class distributions that reflect genuine, tile-specific
  terrain differences rather than an artificial forced balance
  (Section~\ref{sec:labelling});
\item Trained Model A and Model B checkpoints, reaching a
  confusion-matrix-verified, non-collapsed mIoU of 0.318 and 0.316
  respectively on held-out real captures under clean sensing conditions
  (Section~\ref{sec:hazard-perf});
\item The first real, quantitative confirmation of this project's
  central hypothesis: altimeter fusion retains substantially more
  segmentation accuracy than LiDAR-only perception as simulated
  radiation dose rises, with the mIoU gap growing from $+0.022$ to a
  stable $+0.086$ (Section~\ref{sec:rad-comparison});
\item A neuro-symbolic decision layer that computes a radiation-dose-
  dependent sensor trust score directly from the physical noise model,
  tightens its landing-site confidence and clearance requirements as
  trust falls, and abstains from committing to a site when the two
  models disagree (Section~\ref{sec:decision}, evaluated in
  Section~\ref{sec:decision-eval}).
\end{itemize}

\begin{figure*}[t]
\centering
\begin{tikzpicture}[
    node distance=6mm and 8mm,
    box/.style={draw, rounded corners, align=center, font=\footnotesize, minimum height=1.05cm, text width=2.55cm},
    done/.style={box, fill=black!8},
    partial/.style={box, fill=black!3, dashed},
    arr/.style={-{Latex}, thick}
]
\node[done] (dtm) {5 Europa DTMs\\(Obj.\,1)};
\node[done, right=of dtm] (fbm) {fBm terrain\\enhancement (Obj.\,2)};
\node[done, right=of fbm] (sim) {Gazebo/ROS2\\sensor sim (Obj.\,3a)};
\node[partial, right=of sim] (cap) {Capture sweep\\+ labels (Obj.\,3b/4)};

\node[done, below=of cap, xshift=-2.1cm] (train) {Train Model\\A \& B (Obj.\,5/6)};
\node[done, below=of cap, xshift=2.1cm] (rad) {Radiation-level\\captures (Obj.\,7)};
\node[fit=(train)(rad), inner sep=0pt] (row2) {};
\node[done, below=6mm of row2] (compare) {Compare mIoU\\vs.\ dose (Obj.\,8)};

\draw[arr] (dtm) -- (fbm);
\draw[arr] (fbm) -- (sim);
\draw[arr] (sim) -- (cap);
\draw[arr] (cap.south) -- ++(0,-3mm) -| (train.north);
\draw[arr] (cap.south) -- ++(0,-3mm) -| (rad.north);
\draw[arr] (train.south) |- (compare.west);
\draw[arr] (rad.south) |- (compare.east);
\end{tikzpicture}
\caption{The eight-objective methodology pipeline. Solid: complete and
live-verified, including the central mIoU-vs-dose comparison (Obj.\,8),
now obtained on a real, balanced capture (Section~\ref{sec:rad-comparison}).
Light dashed: the capture-and-labelling stage is complete and real but
not yet at the full $\sim$345,000-sample, 23-tile target scale
(Section~\ref{sec:future}).}
\label{fig:pipeline}
\end{figure*}
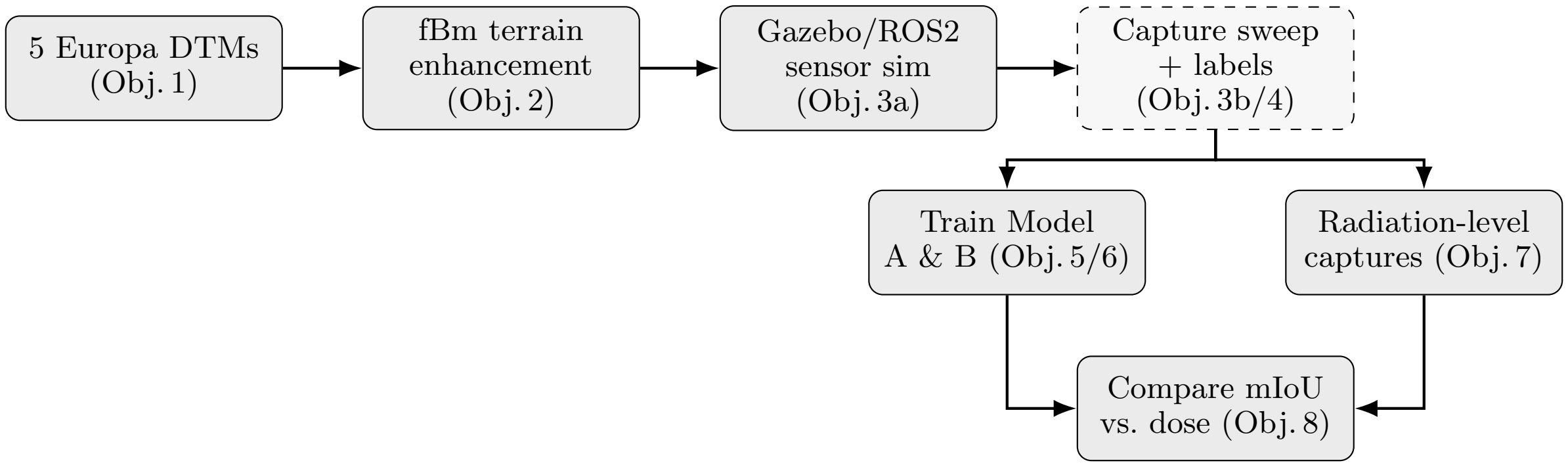

\section{Related Work}

\textbf{Terrain data and roughness statistics.} The five NASA/USGS
Controlled Europa DTMs used in this work were assessed for coverage and
reliability by Bland et al.\ \cite{bland2021}. Steinbrugge et al.\
\cite{steinbrugge2020} derived Europa's surface roughness from Galileo
stereo images as a Hurst exponent and unity-scale roughness parameter
per terrain type, which the authors use directly to calibrate the
terrain synthesis (Section~\ref{sec:terrain}). Similar procedural
terrain synthesis has been used to generate landing-scale detail for
Titan \cite{ciabatti2021}, and Gazebo-based sensor simulation has
precedent in networked robotic systems for emergency response
\cite{maries2025}, as well as in LiDAR-based robotic perception and
synthetic-data generation \cite{balamurali2024}, though not, to the
authors' knowledge, for a planetary landing sensor rig at Europa's scale
and radiation environment.

\textbf{Autonomous hazard detection.} NASA's ALHAT programme established
the classical, geometry-based approach to planetary hazard detection:
DEM-derived slope and roughness thresholds evaluated against a lander's
physical tolerances \cite{epp2007,brady2007,ivanov2013}, later flight-
tested on the Morpheus vehicle \cite{trawny2015}, extended in
next-generation NASA hazard detection system work \cite{restrepo2020},
and deployed operationally as Terrain-Relative Navigation on Mars 2020
\cite{way2022}. Radar-altimeter fusion for descent guidance has
precedent in Chang'e-3's powered descent \cite{li2016}, though not
combined with a LiDAR hazard-segmentation network or evaluated under
sensor degradation, as the authors do here. Wagner et al.\
\cite{wagner2024} prototype autonomy software for a Europa lander
mission concept more broadly, motivating the kind of onboard perception
this paper addresses specifically. More recent work applies deep
learning directly to the segmentation problem: Tomita et al.\
\cite{tomita2022} use a Bayesian U-Net for planetary landing
segmentation and, notably, the noise-level toggling methodology this
paper adopts for its own radiation degradation study; Ciabatti et al.\
\cite{ciabatti2021} apply deep reinforcement learning to autonomous
landing site selection. The authors adopt the U-Net architecture
\cite{ronneberger2015} as the segmentation baseline, consistent with
this literature, but apply it to Europa terrain specifically, which none
of the above address.

\textbf{Sensing hardware and radiation effects.} The Europa Lidar Sensor
Assembly (ELSA) is NASA/JPL's flight instrument concept for this
mission, with two brassboard variants field-tested and reported
separately \cite{katake2025,skelly2022}. Radiation-induced degradation
of avalanche photodiode LiDAR detectors (increased dark current, reduced
quantum efficiency, and pixel dropout) has been characterised in
laboratory studies \cite{sun2018}, but not, to the authors' knowledge,
propagated through an end-to-end simulated descent and hazard
segmentation pipeline and then compared against a sensor-fusion
countermeasure, which is the specific gap this project addresses.

\section{System Design and Methodology}

\subsection{Terrain Data and fBm Enhancement}
\label{sec:terrain}

All five NASA/USGS Controlled Europa DTMs at this resolution class were
used: Rhadamanthys Linea (chaos terrain, the primary training site),
Cilix and Pwyll craters (crater/ejecta), and Yelland Ridges and Agenor
Linea (ridged plains). Table~\ref{tab:sites} summarises site properties.
Since real Europa topographic data is resolved only to 58--719\,m/px,
far coarser than metre-scale lander hazards, the authors inject
calibrated fractional Brownian motion (fBm) roughness, matched per
terrain type to the roughness statistics of Steinbrugge et al.\
\cite{steinbrugge2020} ($H=0.69\pm0.05$, $\sigma_0=1.31$\,m for chaos
terrain; weaker-sourced estimates of $\sigma_0\approx0.6$\,m and
$\approx0.5$\,m for ridged plains and crater/ejecta respectively).
Enhanced terrain resolution is $\sim$1--4\,m/px depending on site, with
coverage extended to 23 physically distinct tiles across all five
sites, sized to each site's real extent and grid-searched to guarantee
non-extrapolated, real data in every tile; the experiments reported in
Section~\ref{sec:evaluation} draw on 28 of these tiles (Rhadamanthys and
Pwyll Crater for training, Yelland Ridges and two further Pwyll Crater
tiles held out), with the remaining tiles reserved for the full-scale
sweep described in Section~\ref{sec:future}.

Algorithm~\ref{alg:fbm} summarises the enhancement procedure. The real
DTM patch is bicubic-upsampled to supply trusted low-frequency relief;
an isotropic fBm field is separately synthesised in the frequency domain
with power spectral density $P(k)\propto k^{-(2H+2)}$ (the 2D
generalisation of the 1D fBm spectrum), rescaled so its RMS one-pixel
height difference matches the target structure function
$\sigma_0\,dx^{H}$ from Table~\ref{tab:sites}'s source statistics, then
high-pass filtered at the source DTM's native pixel spacing so it only
ever contributes detail \emph{finer} than the real data already
supplies, avoiding any double-counting of real low-frequency relief.

\begin{algorithm}[t]
\caption{Per-terrain-type fBm roughness enhancement}
\label{alg:fbm}
\begin{algorithmic}[1]
\Require coarse DTM patch $E$ (resolution $r_{\mathrm{src}}$); target
  resolution $r_{\mathrm{tgt}}$; terrain-type parameters $(H,\sigma_0)$
  (Table~\ref{tab:sites})
\State $L \gets \textsc{BicubicUpsample}(E, r_{\mathrm{src}}\!\to\!r_{\mathrm{tgt}})$ \Comment{trusted low-frequency relief}
\State $N \gets$ complex white noise on $L$'s grid
\State $k \gets$ radial spatial frequency of each grid cell
\State $F \gets \textsc{IFFT}\bigl(N \cdot k^{-(H+1)}\bigr)$ \Comment{$P(k)\propto k^{-(2H+2)}$, DC term removed}
\State $s \gets \bigl(\sigma_0\, r_{\mathrm{tgt}}^{H}\bigr) \,/\, \mathrm{RMS}(\nabla_1 F)$ \Comment{calibrate to Table~\ref{tab:sites}'s $\sigma_0$}
\State $D \gets \textsc{Highpass}(s\cdot F,\ \text{cutoff}=r_{\mathrm{src}})$ \Comment{finer than the real DTM only}
\State \Return $L + D$ \Comment{enhanced terrain}
\end{algorithmic}
\end{algorithm}

\begin{table}[t]
\centering
\small
\caption{Europa DTM sites used in this work.}
\label{tab:sites}
\begin{tabular}{@{}lccc@{}}
\toprule
Site & Terrain type & Native res. & Tiles \\
\midrule
Rhadamanthys & Chaos & $\sim$182\,m/px & 8 \\
Cilix Crater & Crater/ejecta & $\sim$237\,m/px & 3 \\
Yelland Ridges & Ridged plains & $\sim$58\,m/px & 3 \\
Agenor Linea & Ridged plains & $\sim$442\,m/px & 6 \\
Pwyll Crater & Crater/ejecta & $\sim$719\,m/px & 3 \\
\bottomrule
\end{tabular}
\end{table}

\begin{figure*}[t]
\centering
\includegraphics[width=0.32\textwidth]{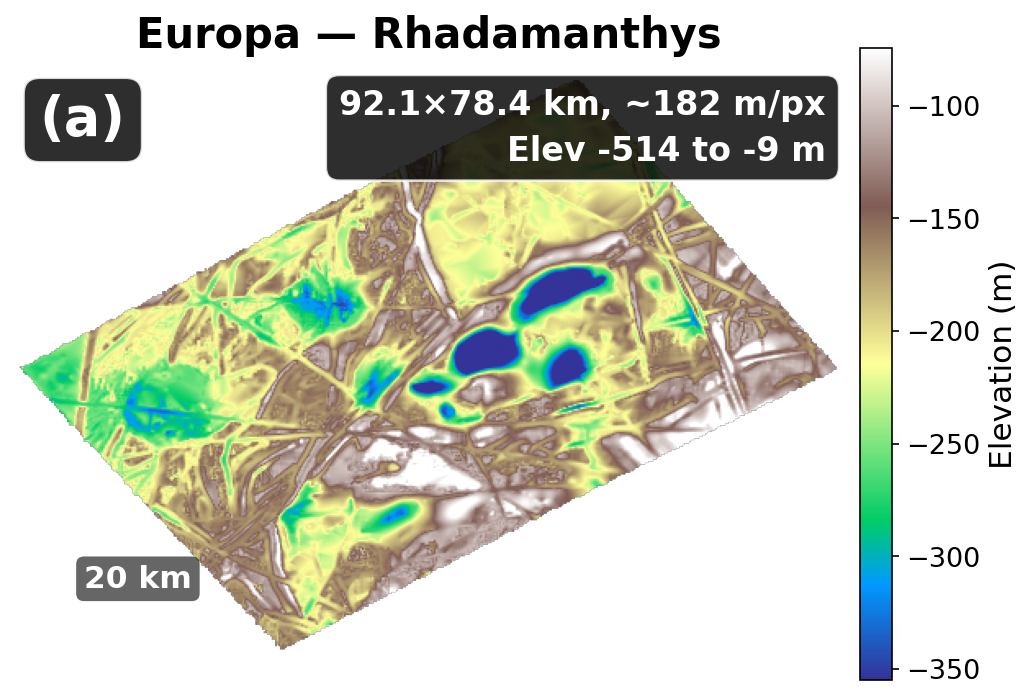}\hfill
\includegraphics[width=0.32\textwidth]{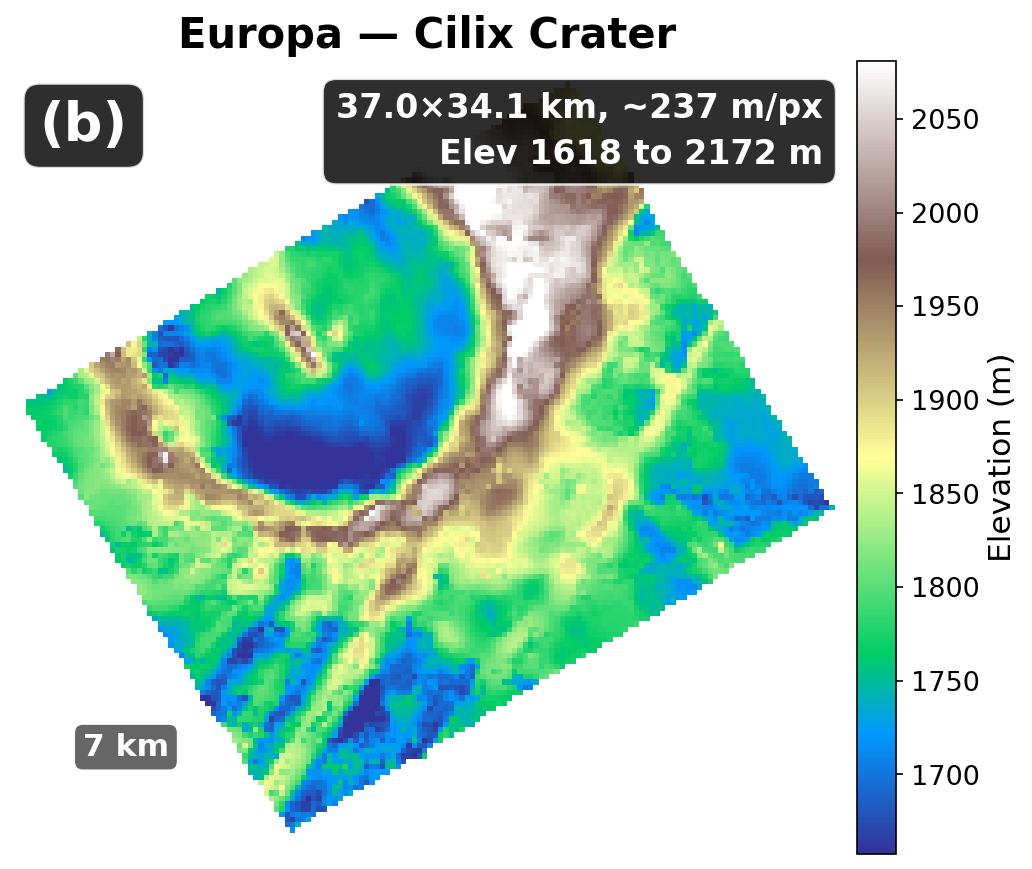}\hfill
\includegraphics[width=0.32\textwidth]{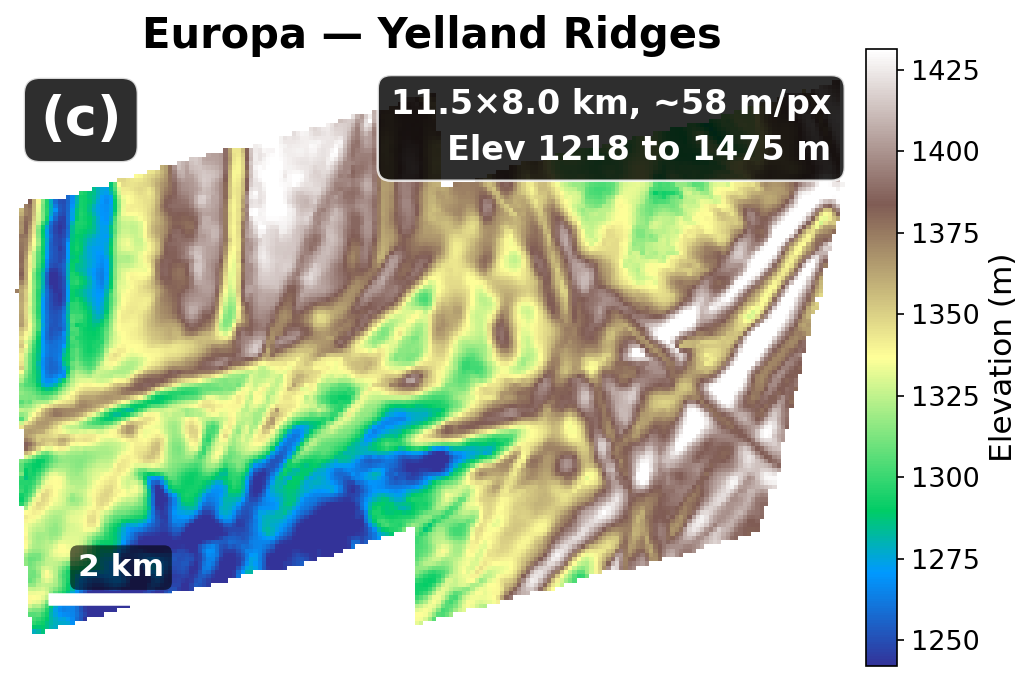}

\vspace{2mm}
\includegraphics[width=0.48\textwidth]{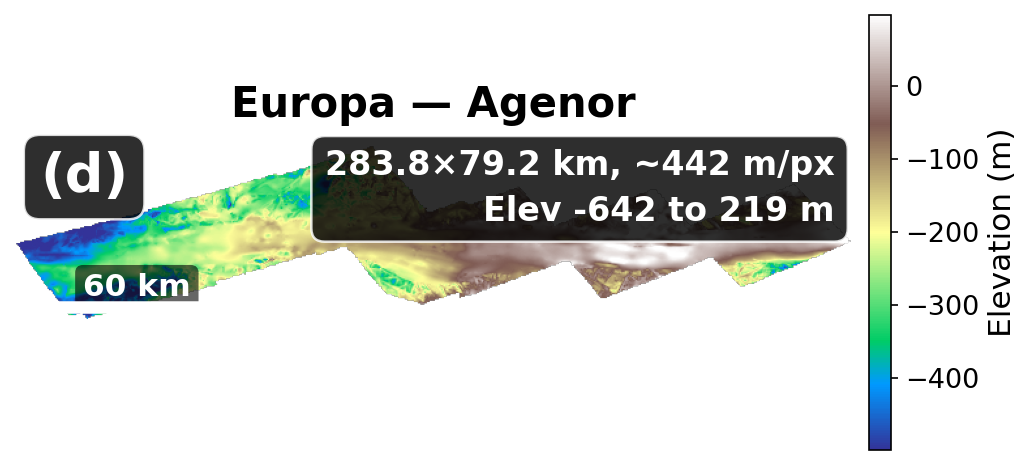}\hfill
\includegraphics[width=0.48\textwidth]{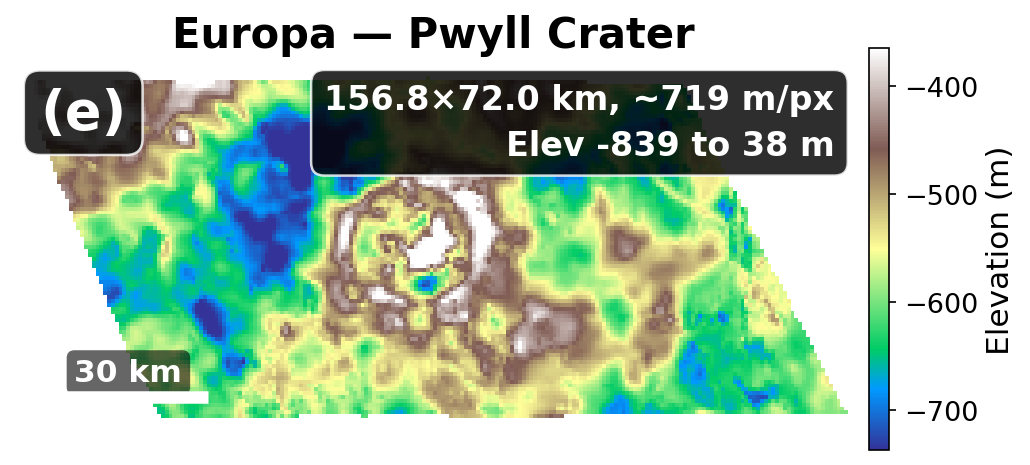}
\caption{Elevation renders of all five Europa DTM sites used in this
work, produced by the authors' own terrain processing pipeline (native
DTM elevation, before fBm enhancement). Left to right, top row:
(a)~Rhadamanthys (chaos, primary training site), (b)~Cilix Crater
(crater/ejecta), (c)~Yelland Ridges (ridged plains, held out for
radiation-level evaluation). Bottom row: (d)~Agenor Linea (ridged
plains) and (e)~Pwyll Crater (crater/ejecta, partially held out). Note
the visibly different characteristic roughness and morphology between
chaos and ridged-plains/crater terrain, consistent with the roughness
statistics in Section~\ref{sec:terrain}.}
\label{fig:sites}
\end{figure*}

\subsection{Gazebo/ROS2 Simulation Environment}
\label{sec:sim}

A complete sensor simulation environment has been built and verified
against a live Gazebo Harmonic (gz-sim 8.10) instance. A static descent
platform carries a downward-facing flash LiDAR and radar altimeter, both
parameterised to the Sigma Space ELSA brassboard's Anza-Borrego
field-test results \cite{katake2025}: 3.6\,cm (1$\sigma$) range
precision, an 11.4$^\circ$ field of view derived from the instrument's
documented 100\,m footprint at 500\,m altitude, and a 256$\times$256
array (a deliberate compute-tractability compromise against the real
chip's native 16$\times$16 array and its documented 2000$\times$2000
scanned output). The radar altimeter is modelled as a physically
separate microwave instrument rather than ELSA's own altimetry sub-mode.
This is a deliberate simplification, not a claim that ELSA lacks
altimetry: ELSA's altimetry and hazard-detection DEM-mapping functions
run on the same APD/GmAPD-class photon-counting optical head
\cite{katake2025}, whose dark current and quantum efficiency degrade
progressively from approximately 10\,krad(Si) regardless of its
rad-hardened readout electronics, which target survival (not
undegraded performance) to 300\,krad(Si) \cite{sun2018}. A true
microwave radar transducer is inherently insensitive to this class of
damage at Europa-relevant doses; that distinction, not an assumption
that ELSA itself is radiation-immune, is the physical basis for treating
the fused channel as radiation-robust in this work. The simulated
altimeter returns a single scalar height-above-ground reading per
capture, not a spatial map.

\begin{figure}[t]
\centering
\includegraphics[width=\columnwidth]{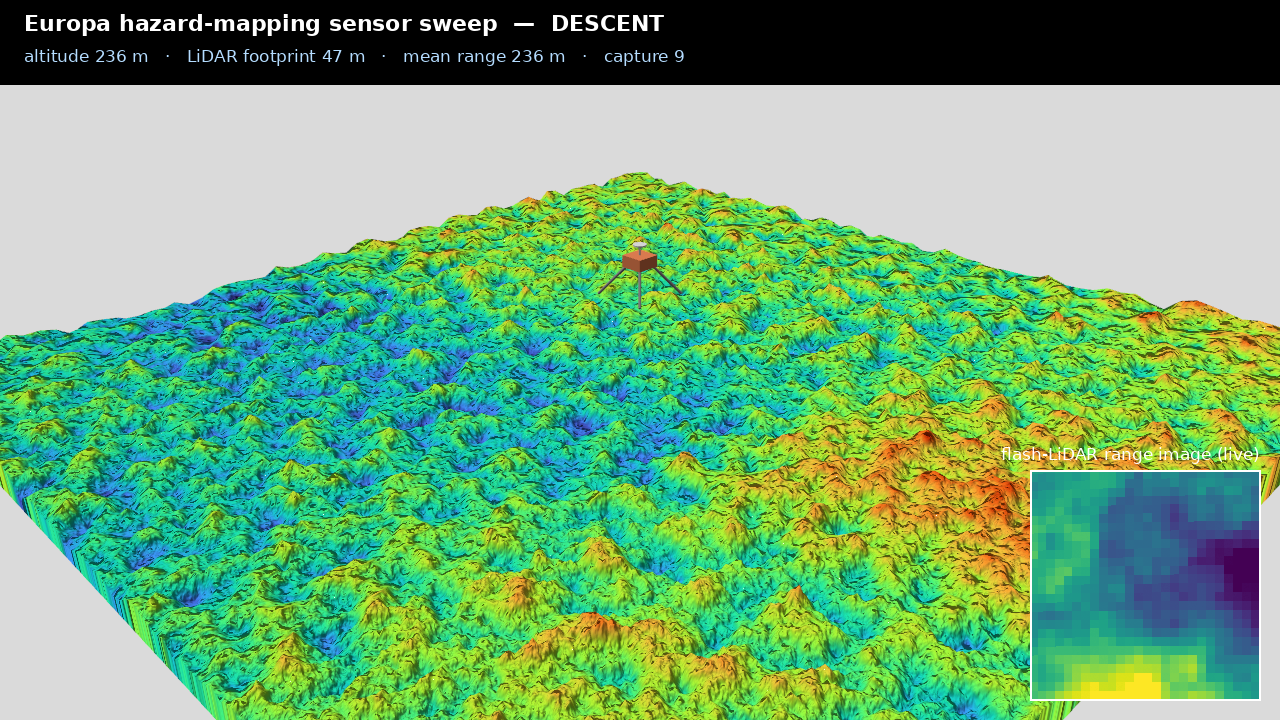}
\caption{Live Gazebo capture: the descent platform over fBm-enhanced
Rhadamanthys chaos terrain, with the flash-LiDAR range image (inset)
updating in real time as the platform is swept across the tile.}
\label{fig:sweep}
\end{figure}

Figure~\ref{fig:sweep} shows the platform descending over enhanced
Rhadamanthys chaos terrain, with a live flash-LiDAR range image inset.
Building this simulation surfaced three real defects in the underlying
engine, each confirmed and corrected against the live instance rather
than assumed from documentation:
\begin{itemize}
\item The heightmap's world position was double-shifted: gz-sim already
  centres a heightmap on its collision origin, so an additional
  \texttt{-size/2} offset (following what appeared to be the documented
  convention) placed the terrain's origin on its corner rather than its
  centre, causing every off-origin sensor query to walk off the mesh
  edge and return an invalid range.
\item The pixel-to-world mapping requires a vertical flip: gz-sim loads
  a heightmap image with row 0 at world $+Y$, opposite to the naive
  row-index-to-world-Y assumption.
\item On this engine build, a nadir-pointing \texttt{gpu\_lidar} sensor
  only returns valid rays for scan angles strictly less than zero on
  each axis, so a symmetric field of view yields only 25\% sensor
  coverage. The fix (an all-negative field of view) shifts the sensed
  footprint off the true nadir point by a fixed, altitude-dependent
  offset; the authors found live that no sensor pose rotation
  compensates for this (it is a structural property of the gimbal near
  pitch\,$=\pi/2$), and instead compensate by offsetting the platform's
  commanded position so the sensed footprint lands on the intended
  target.
\end{itemize}

\subsection{Dataset Generation and the Radiation Model}
\label{sec:dataset}

The capture procedure teleports the platform to a target position and
altitude, steps the paused simulation forward a fixed number of
timesteps, and reads the resulting LiDAR and altimeter sensor topics.
Profiling this procedure revealed that per-sample subprocess spawning
for each sensor read, not simulation time itself, dominated capture cost
(2.49\,s/sample); replacing this with a persistent topic subscriber per
sensor, opened once per world rather than once per sample, and merging
the settle-and-capture steps into a single simulation step, reduced this
to 0.83--1.05\,s/sample, confirmed live and making a full-scale sweep of
the planned $\sim$345,000-sample dataset practical within tens of
GPU-hours rather than weeks of single-process time.

Radiation degradation is modelled as five severity levels spanning 0 to
300\,krad(Si) (Table~\ref{tab:rad}), scaling the flash-LiDAR's Gaussian
range noise and pixel dropout ("no-return") fraction with dose,
following the noise-level-toggling methodology of Tomita et al.\
\cite{tomita2022}. The radar altimeter's noise is held constant across
all five levels: this is the specific, physically-motivated asymmetry
the fusion model is designed to exploit, and the reason it is expected
to degrade more gracefully than a LiDAR-only model as dose rises.
Dropped-out ("no-return") LiDAR pixels are filled with the mean of that
sample's own valid-range pixels before being passed to the network,
rather than with zero: zero is a range value roughly 100\,m away from
anything the models see during clean training and was found, via a
controlled ablation on frozen checkpoints, to substantially and
artificially depress the apparent radiation-degraded mIoU of both models
(Model A at 300\,krad(Si): 0.028 under zero-fill versus 0.142 under
mean-fill) by presenting an input value the network had never
encountered, rather than reflecting a genuine sensing limitation; all
results in Section~\ref{sec:rad-comparison} use the mean-fill handling.

\begin{table}[t]
\centering
\scriptsize
\caption{Radiation severity levels and their effect on sensor noise.
$\sigma_L$, $\sigma_A$: LiDAR and altimeter range-noise std.\ dev.\ (m).}
\label{tab:rad}
\begin{tabular}{@{}ccccc@{}}
\toprule
Level & Dose (krad) & $\sigma_L$ & Dropout & $\sigma_A$ \\
\midrule
0 & 0   & 0.036 & 0\%  & 1.375 \\
1 & 75  & 0.072 & 2\%  & 1.375 \\
2 & 150 & 0.144 & 8\%  & 1.375 \\
3 & 225 & 0.288 & 18\% & 1.375 \\
4 & 300 & 0.576 & 30\% & 1.375 \\
\bottomrule
\end{tabular}
\end{table}

\subsection{Automatic Hazard Labelling Scheme}
\label{sec:labelling}

\begin{figure*}[t]
\centering
\includegraphics[width=0.95\textwidth]{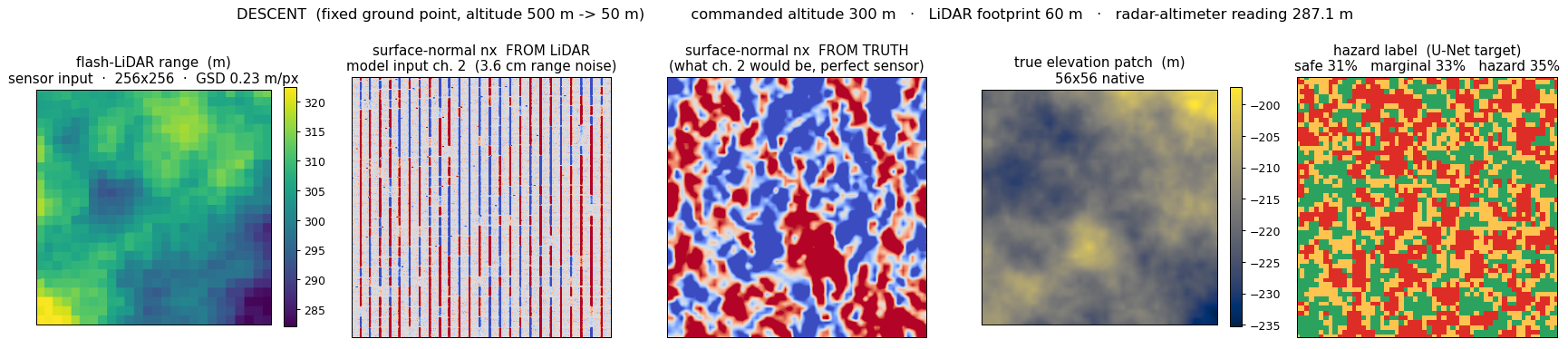}
\caption{One captured sample's full channel decomposition: LiDAR range,
the LiDAR-derived surface normal (noise-dominated at low altitude and
since dropped from the model inputs, Section~\ref{sec:model}), the true
elevation patch, and the resulting hazard label (an earlier,
relative-scheme labelling, prior to the fix described below, shown here
to illustrate the salt-and-pepper artefact that motivated it).}
\label{fig:dataset}
\end{figure*}

Fixed, absolute Mars-heritage hazard thresholds (ALHAT-derived, on the
order of 5$^\circ$/0.2\,m for a safe classification) were tested
directly against the enhanced terrain and rejected: they classified
essentially 100\% of every site as hazardous at every altitude tested,
since real Europa roughness statistics are several times past what
those Mars/Moon-derived numbers assume. A relative scheme, ranking every
candidate patch by combined slope-and-roughness severity within its own
tile and taking terciles, avoids this failure but has its own cost: it
guarantees an artificial 33/33/33 class balance on every tile regardless
of whether anything in that tile is physically dangerous, and produced a
spatially incoherent, high-frequency ("salt-and-pepper") hazard mask
when applied at too small a spatial averaging window, visible in the
rightmost panel of Figure~\ref{fig:dataset}.

The authors subsequently derived an absolute threshold from first
principles: real per-terrain-type roughness statistics
(Section~\ref{sec:terrain}) converted to an expected local slope via the
terrain's own structure function, cross-referenced against Mars-heritage
lander slope tolerances and the qualitative design intent of an active,
terrain-conforming stabilizer system described in the Europa Lander
Science Definition Team report \cite{hand2017sdt} (rather than a rigid
footpad, for which the report specifies no numeric geometry). This gives
a slope/roughness threshold of 15$^\circ$/1.5\,m (safe) to
30$^\circ$/3.0\,m (hazardous), evaluated at an 8\,m spatial window that
also resolved the salt-and-pepper artefact (both slope and roughness are
now averaged over the same physical scale, whereas the relative scheme
had inconsistently smoothed only one of the two). Unlike the relative
scheme, this does not force balanced classes: applied to real captured
terrain, the chaos-terrain training tile came back 100\% hazardous and
zero\% safe, a genuine and, the authors argue, more scientifically
honest result than an artificially balanced label would have given.
Table~\ref{tab:balance} reports the real per-tile class balance this
scheme produces on captured data: the two crater/ejecta tiles, of the
same terrain type, differ substantially from each other (1--36\% safe),
demonstrating that this scheme captures real site-to-site physical
variation rather than an arbitrary terrain-type label, it also means
the safe class is thinly represented in the chaos and ridged-plains
tiles specifically, a limitation Section~\ref{sec:future} addresses
directly.

\begin{table}[t]
\centering
\small
\caption{Real per-tile class balance under the absolute hazard threshold.}
\label{tab:balance}
\begin{tabular}{@{}lccc@{}}
\toprule
Tile & Safe & Marginal & Hazardous \\
\midrule
Rhadamanthys (chaos) & 0.0\%  & 0.0\%  & 100.0\% \\
Cilix (crater)       & 1.3\%  & 86.1\% & 12.6\%  \\
Pwyll (crater)        & 35.5\% & 62.2\% & 2.3\%   \\
Yelland (ridged, held out) & 0.0\% & 58.7\% & 41.3\% \\
\bottomrule
\end{tabular}
\end{table}

\subsection{Model Architecture}
\label{sec:model}

Model A and Model B are the same from-scratch 3-class U-Net architecture
(four downsampling stages, 16 base channels, $\sim$1.94\,M parameters),
differing only in input channel count: Model A takes a single-channel
input (LiDAR range only); Model B takes the same range channel plus a
second channel, the single altimeter reading broadcast uniformly across
the spatial grid. Holding the architecture identical isolates the fused
channel as the only experimental variable. This is a revision from an
earlier version of both models, which additionally took two
LiDAR-derived surface-normal channels computed by finite-differencing
the range image; inspecting captured samples showed these channels are
noise-dominated at low altitude, since the sensor's range noise is a
fixed 3.6\,cm regardless of altitude while ground-sample distance shrinks
with it, so the finite-difference gradient's signal-to-noise ratio falls
from $\sim$2.7 at 500\,m to $\sim$0.27 at 50\,m. The surface-normal
channels were dropped in favour of the raw range image alone, letting
the network's own convolutional layers learn spatial gradient features
implicitly at whatever scale the data supports, rather than supplying a
hand-computed feature that becomes unreliable precisely as the lander
approaches the surface.

Both models are trained with the Adam optimiser (initial learning rate
$1\times10^{-3}$, batch size 16) for 30 epochs, using a loss combining
inverse-frequency-weighted cross-entropy ($w_c = k / (f_c + \epsilon)$,
where $f_c$ is class $c$'s observed pixel frequency in the training set,
$\epsilon=10^{-6}$, and $k$ is chosen so weights sum to the number of
classes) with soft Dice loss, a \texttt{ReduceLROnPlateau} scheduler
(halving the learning rate after 4 epochs without a new best validation
mIoU), and random 90$^\circ$-rotation and flip augmentation applied
identically to the input and its mask on the training split only.
Training and evaluation were run on consumer hardware (Apple M2, via
PyTorch's Metal backend). An earlier training configuration, the same
loss and scheduler but with 32 base channels ($\sim$7.8\,M parameters)
and batch size 8, exhibited a persistent instability, oscillating
between distinct validation-mIoU bands across epochs rather than
converging; reducing model capacity and increasing batch size together
(not either change alone) resolved this and produced the first
genuinely converged, non-collapsed training run reported in
Section~\ref{sec:hazard-perf}, verified at every stage against the full
per-class confusion matrix rather than the headline mIoU alone, since
several earlier, better-looking results in this project turned out to
be collapses (a single class predicted everywhere) that happened to
score well by coincidence.

\subsection{Neuro-symbolic Decision Layer}
\label{sec:decision}

An extension proposed in this study places an explicit rule engine on
top of the U-Net's output hazard map rather than treating the
segmentation as the final product. The rule engine (i) searches for the
largest contiguous safe region at least as large as the lander's
footprint, eroded by a clearance margin, and (ii) computes a
radiation-dose-dependent sensor trust score directly from the physical
noise model in Table~\ref{tab:rad} (not inferred from the network's own
confidence) that widens the required confidence threshold and clearance
margin, or triggers an explicit abstain rather than a commit, as the
LiDAR-derived map becomes less trustworthy.

Algorithm~\ref{alg:decide} summarises the decision rule. Model B's
per-pixel class probabilities are always the primary map searched for a
landing site; Model A is consulted only as a disagreement check on
whichever site is found, and the confidence threshold $\tau$ and
clearance margin $m$ tighten monotonically as LiDAR trust falls, rather
than being fixed constants; the only learned component in the whole
procedure is the U-Net itself, and everything downstream of its output
is an explicit, auditable rule. Section~\ref{sec:decision-eval} reports
this rule's behaviour under a synthetic test constructed to match this
project's own premise.

\begin{algorithm}[t]
\caption{Neuro-symbolic landing-site decision}
\label{alg:decide}
\begin{algorithmic}[1]
\Require class probability maps $P_A, P_B$ (Models A, B); severity
  level $\ell$; footpad area $a_{\min}$; base threshold $\tau_0$, base
  margin $m_0$; disagreement limit $d_{\max}$
\State $t_L \gets \textsc{LidarTrust}(\ell)$ \Comment{from Table~\ref{tab:rad}, not learned}
\State $\tau \gets \tau_0 + (0.9-\tau_0)\cdot(1-t_L)$ \Comment{stricter as trust falls}
\State $m \gets m_0 \cdot \bigl(1 + 2(1-t_L)\bigr)$
\State $S \gets \{\,p : P_B(\text{safe})[p] \ge \tau\,\}$ \Comment{candidate safe pixels}
\State $S \gets \textsc{Erode}(S, m)$ \Comment{clearance buffer}
\State $R \gets$ largest connected component of $S$ with area $\ge a_{\min}$
\If{no such $R$ exists}
  \State \Return \textsc{Abstain} (``no region survives $\tau$, $m$'')
\EndIf
\State $\delta \gets \text{mean}_{p \in R}\, P_A(\text{hazardous})[p]$
\If{$\delta > d_{\max}$}
  \State \Return \textsc{Abstain} (``Models A/B disagree on $R$'')
\EndIf
\State \Return \textsc{Commit}(centroid of $R$)
\end{algorithmic}
\end{algorithm}

\section{Experimental Evaluation}
\label{sec:evaluation}

This section reports the quantitative findings produced by the system
described in Section~\ref{sec:model}: hazard-segmentation performance
under clean sensing conditions, the comparative evaluation under
simulated radiation degradation that is this project's central
hypothesis, and the neuro-symbolic decision layer's behaviour as a
function of that degradation.

\subsection{Hazard-Segmentation Performance}
\label{sec:hazard-perf}

\begin{figure}[t]
\centering
\includegraphics[width=\columnwidth]{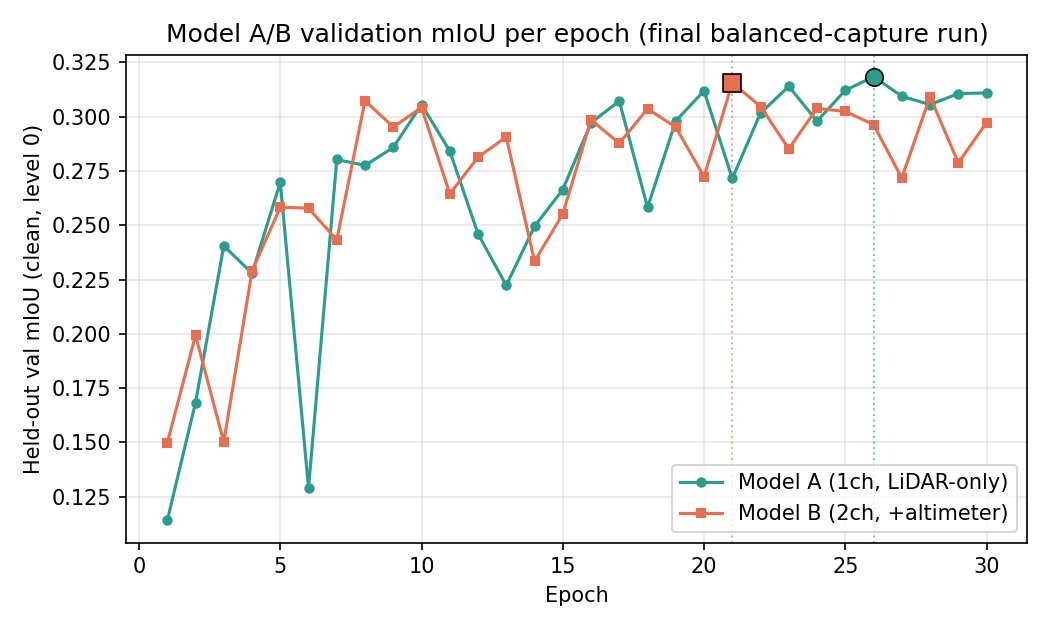}
\caption{Held-out validation mIoU per epoch for Model A and Model B, on
the final training recipe (Section~\ref{sec:model}). Markers indicate
each model's best (checkpointed) epoch.}
\label{fig:training}
\end{figure}

Model A and Model B were trained on 5,625 real captured samples (25
tiles: 8 Rhadamanthys chaos-terrain tiles and 17 Pwyll Crater
crater/ejecta tiles, clean sensing conditions only) and evaluated
throughout training on 675 held-out samples (3 tiles: one Pwyll Crater
tile set aside within the training site, and the entire Yelland Ridges
ridged-plains site, a terrain type absent from training). Each sample is
a 256$\times$256 three-class (safe/marginal/hazardous) segmentation
problem. Figure~\ref{fig:training} shows validation mIoU per epoch for
both models under the recipe described in Section~\ref{sec:model};
Table~\ref{tab:clean-perf} reports each model's best checkpoint,
selected and reported by validation mIoU and confirmed non-collapsed via
its full confusion matrix. The two models perform comparably under
clean conditions (mIoU 0.318 vs.\ 0.316), as expected since they share
an architecture and differ only in a single, spatially-constant
altimeter channel; Section~\ref{sec:rad-comparison} shows this parity is
specific to clean conditions.

\begin{table}[t]
\centering
\small
\caption{Clean-condition (level 0) hazard-segmentation performance,
best checkpoint.}
\label{tab:clean-perf}
\begin{tabular}{@{}lcccc@{}}
\toprule
Model & mIoU & IoU$_{\text{safe}}$ & IoU$_{\text{marg.}}$ & IoU$_{\text{haz.}}$ \\
\midrule
A (1ch, LiDAR-only) & 0.318 & 0.242 & 0.393 & 0.321 \\
B (2ch, +altimeter) & 0.316 & 0.318 & 0.367 & 0.262 \\
\bottomrule
\end{tabular}
\end{table}

\subsection{Radiation-Degradation Comparison}
\label{sec:rad-comparison}

\begin{figure}[t]
\centering
\includegraphics[width=\columnwidth]{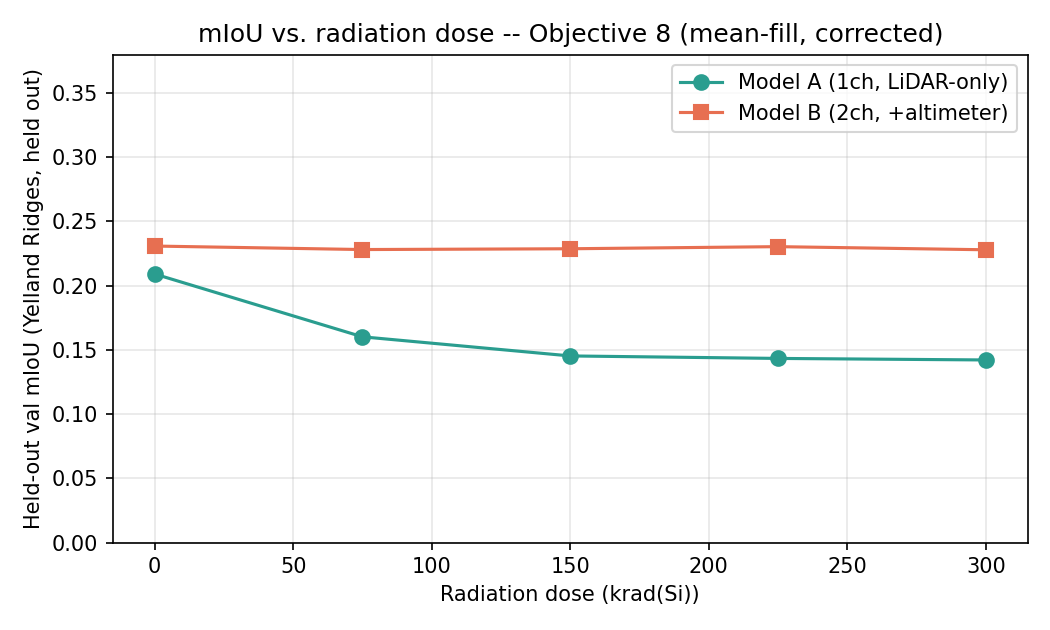}
\caption{Held-out mIoU vs.\ radiation dose, Model A (LiDAR-only) vs.\
Model B (LiDAR+altimeter), mean-fill dropout handling
(Section~\ref{sec:dataset}).}
\label{fig:radiation}
\end{figure}

Both frozen checkpoints from Section~\ref{sec:hazard-perf} were
re-evaluated, without any retraining, against real captures of the
held-out Yelland Ridges tile at all five radiation severity levels
(Table~\ref{tab:rad}; 225 samples per level). Since Table~\ref{tab:balance}
shows this tile contains no safe-labelled pixels, this comparison
specifically measures each model's marginal/hazardous discrimination
under radiation; extending it to a safe-representative held-out tile is
noted in Section~\ref{sec:future}. Figure~\ref{fig:radiation} and
Table~\ref{tab:rad-results} report the result. At zero dose the two
models are close (mIoU 0.209 vs.\ 0.231, consistent with
Table~\ref{tab:clean-perf}); as dose rises, Model A's mIoU falls
steadily to 0.142 at 300\,krad(Si), while Model B's stays essentially
flat (0.231 to 0.228). The gap (B$-$A) grows from $+0.022$ at zero dose
to a stable $+0.086$ plateau from 150\,krad(Si) onward. Per-class IoU
shows this is driven almost entirely by marginal-class discrimination:
Model A's marginal IoU collapses from 0.282 at level 0 to effectively
zero (0.0003) at level 4, while its hazardous IoU is stable
(0.345$\to$0.426); Model B's marginal IoU instead \emph{improves} across
the same range (0.408$\to$0.456), with hazardous IoU declining more
gently (0.285$\to$0.228). This is the central, hypothesis-confirming
result of this project: the radiation-robust altimeter channel lets
Model B retain genuine discrimination between the two harder classes as
the LiDAR channel degrades, rather than collapsing toward a single
dominant class as Model A does.

\begin{table}[t]
\centering
\small
\caption{mIoU vs.\ radiation dose, held-out Yelland Ridges tile.}
\label{tab:rad-results}
\begin{tabular}{@{}ccccc@{}}
\toprule
Level & Dose (krad) & Model A & Model B & $\Delta$(B$-$A) \\
\midrule
0 & 0   & 0.209 & 0.231 & $+0.022$ \\
1 & 75  & 0.160 & 0.228 & $+0.068$ \\
2 & 150 & 0.145 & 0.229 & $+0.083$ \\
3 & 225 & 0.143 & 0.230 & $+0.087$ \\
4 & 300 & 0.142 & 0.228 & $+0.086$ \\
\bottomrule
\end{tabular}
\end{table}

\subsection{Neuro-symbolic Decision Evaluation}
\label{sec:decision-eval}

The decision layer of Section~\ref{sec:decision} was evaluated on a
synthetic test constructed to match this project's own premise: Model
B's map remaining reliable while Model A's degrades with simulated dose.
Table~\ref{tab:decision} reports the sensor trust score computed
directly from Table~\ref{tab:rad} at each severity level and the
resulting decision outcome. The decision layer committed to a landing
site at low radiation levels with visibly tightening margins, then
correctly abstained at high radiation levels purely because the two
models' outputs disagreed, reframing the evaluation from ``how much does
raw accuracy drop'' to ``does the system know when to stop trusting
itself.'' This test used synthetic probability maps, not the real
Model A/B outputs from Section~\ref{sec:rad-comparison}; running the
same rule directly on the frozen checkpoints' real radiation-level
outputs is the most immediate next step (Section~\ref{sec:future}).

\begin{table}[t]
\centering
\small
\caption{Synthetic decision-layer test: LiDAR trust score (derived from
Table~\ref{tab:rad}, not learned) and resulting outcome per severity
level.}
\label{tab:decision}
\begin{tabular}{@{}ccl@{}}
\toprule
Level & LiDAR trust score & Outcome \\
\midrule
0 & 1.000 & Commit (tight margin) \\
1 & 0.490 & Commit \\
2 & 0.230 & Commit (widened margin) \\
3 & 0.103 & Abstain (model disagreement) \\
4 & 0.044 & Abstain (model disagreement) \\
\bottomrule
\end{tabular}
\end{table}

\section{Current Status and Future Work}
\label{sec:future}

Every objective in Figure~\ref{fig:pipeline} has now produced a real,
live-verified result on a real, locally-captured dataset, including the
central mIoU-vs-dose comparison (Objective 8,
Section~\ref{sec:rad-comparison}) that was reported as pending in an
earlier phase of this project. Three limitations remain, each with a
concrete next step. First, the radiation-degradation comparison
(Section~\ref{sec:rad-comparison}) used the only held-out tile with
real multi-level radiation captures, which happens to contain no
safe-labelled pixels (Table~\ref{tab:balance}); it therefore
characterises marginal/hazardous discrimination only, and a
safe-representative tile needs to be captured at radiation levels 1--4
to extend it. Second, the decision layer (Section~\ref{sec:decision-eval})
has so far been validated only on a synthetic test matched to this
project's hypothesis, not on the real Model A/B outputs from
Section~\ref{sec:rad-comparison}; the evaluation code for the latter is
implemented, and running it is the most immediate next step. Third, both
models were trained on 5,625 samples from two of the five terrain types
(Table~\ref{tab:sites}); GPU compute access for the full
$\sim$345,000-sample, 23-tile sweep has been requested from the
University of Sydney's Sydney Informatics Hub, targeting their Argus GPU
service, and remains pending at the time of writing.

Immediate next steps, in priority order, are: (i) capturing additional
locally-run tiles deliberately chosen for better safe-class
representation at radiation levels 1--4; (ii) evaluating the
neuro-symbolic decision layer directly on the real, frozen Model A/B
radiation-level outputs rather than the synthetic test reported in
Section~\ref{sec:decision-eval}; (iii) securing the above HPC access to
re-train and re-evaluate both models on the full 23-tile dataset,
testing whether the mIoU gap observed here (Section~\ref{sec:rad-comparison})
holds at full scale and across all five terrain types, including the two
(Cilix Crater, Agenor Linea) not yet used in training; and (iv) refining
the choice of site-selection objective and disagreement weighting in the
decision layer, informed by the real evaluation in (ii).

\section{Conclusion}

This paper has reported a fused LiDAR-altimeter hazard segmentation
pipeline for autonomous Europa landing, built and evaluated end-to-end
from real Europa terrain data through a live Gazebo/ROS2 sensor
simulation to two trained U-Net hazard segmentation models and a
neuro-symbolic decision layer. Three findings are reported. First, an
absolute, physically-derived hazard threshold gives markedly more
informative, tile-specific labels than a rank-based alternative,
evaluated directly against real captured terrain. Second, and centrally,
altimeter fusion (Model B) retains a stable mIoU (0.231$\to$0.228) as
simulated radiation dose rises from 0 to 300\,krad(Si), while LiDAR-only
perception (Model A) degrades substantially (0.209$\to$0.142), with the
gap growing to a stable $+0.086$, the first real, quantitative
confirmation of this project's central hypothesis, specifically
attributable to Model A's collapse in marginal-class discrimination
while Model B retains it. Third, a neuro-symbolic decision layer built
on top of these segmentation outputs can translate this degradation into
an explicit, auditable decision: tightening margins as trust falls and
abstaining once the two models disagree, rather than silently committing
to a less reliable site. This behaviour is demonstrated so far on a
synthetic test matched to the project's hypothesis (Section~\ref{sec:decision-eval});
running the same rule on the real Model A/B outputs from
Section~\ref{sec:rad-comparison}, so the decision layer selects a
landing site from real segmentation output rather than a constructed
example, is the authors' most immediate next step. More broadly, the
pipeline's remaining limitation is scale: these results are obtained on
5,625 training and 675 held-out real samples from two of five captured
terrain types, and extending the same, already-implemented evaluation to
the remaining terrain types and the full $\sim$345,000-sample dataset
via institutional HPC access is ongoing work.

\section*{Acknowledgments}
In accordance with the conference's generative AI usage guidelines,
Claude (Anthropic) was used to assist with software implementation,
verification testing, and drafting of this manuscript; all technical
decisions, experimental results, and conclusions are the authors' own.

\end{document}